\documentclass[10pt]{article}
\usepackage[preprint]{tmlr}
\usepackage[T1]{fontenc}
\usepackage{amsmath,amssymb,booktabs,graphicx,microtype}
\usepackage{caption,float}
\usepackage[hidelinks]{hyperref}
\hypersetup{pdftitle={Watching More or Saying Less? Auditing a Counterfactual Reward for Video-Language RL},pdfauthor={Md Khalequzzaman Sarker Likhon, Md Malek Sarker, Md Ahsan Habib Hridoy}}

\title{Watching More or Saying Less?\\ Auditing a Counterfactual Reward for Video-Language RL}
\author{\name Md Khalequzzaman Sarker Likhon\thanks{Corresponding author.} \email khalequzzamanlikhon@gmail.com \\
\addr Independent Researcher
\AND
\name Md Malek Sarker \email maleksarkerlimon7@gmail.com \\
\addr Independent Researcher
\AND
\name Md Ahsan Habib Hridoy \email ahsan.cse.20220204064@aust.edu \\
\addr Department of Computer Science and Engineering\\
Ahsanullah University of Science and Technology, Dhaka, Bangladesh}
\date{}

\begin{document}
\maketitle

\begin{abstract}
A video-language model trained with reinforcement learning can raise its reward without using the video. A natural remedy is to subtract what an answer would have scored anyway. We test one such reward, the F1 of a list of claims minus the mean F1 that the same claims get at random times, on another clip, and with the two players swapped. We train Qwen2.5-VL-3B on synthetic Overcooked games and test it on human games, with five seeds and plain F1 as the control. At first sight the reward works. The swapped-player score falls by 0.038 on human games ($p=0.01$ over seeds), while F1 does not differ significantly. However, the model also writes about one claim fewer per clip. When we cut both models to the same number of claims, between 47\% and 72\% of the fall disappears, and most of the precision gain is explained by leaving out unreliable types of claim. A smaller difference remains on human games, but on the pilot games a test over seeds no longer distinguishes it from zero. Confidence intervals over test games also suggested a higher reward, which a test over training seeds does not support. On Charades-STA, the analogous reward shows no benefit over plain IoU in three seeds. We recommend matching the amount of output before reading a lower shortcut score as better grounding.
\end{abstract}

\section{Introduction}

Reinforcement learning with verifiable rewards is now a common way to post-train video-language models \citep{feng2025videor1,wang2025timer1}. The reward checks the answer and not how the model reached it, so a policy can improve by exploiting regularities of the task. The risk is an old one. Visual question answering models exploit language priors \citep{goyal2016making}, and baselines that never see the video can be competitive on moment retrieval \citep{otani2020uncovering}. Both are cases of shortcut learning \citep{geirhos2020shortcut}. With RL the shortcut is also optimised directly, as with other proxy rewards \citep{gao2022scaling}.

We first met this problem when we trained a model, with F1 as the reward, to list the events in a short gameplay video. Validation F1 rose from 0.134 to 0.348 in 120 steps. By step 30 every claim was a pickup, the most common event. By step 120 every claim named the player as ``both'', which our matcher accepted for either player. When we rescored that model without free credit for such claims, its F1 was 0 (Appendix~\ref{app:details}).

A natural response is to reward only what depends on the clip. We score the answer, score the same answer against fake versions of the truth, and reward the difference. This needs no extra rollouts, since only the answer is rescored. Our first comparisons looked good. The new reward gave a lower score under swapped players and a higher reward on held-out human games, and a bootstrap interval for that reward excluded zero.

This paper reports what happened when we tried to break that result. We make four findings.
\begin{itemize}
\setlength\itemsep{1pt}
\item About half or more of the apparent reduction in the shortcut comes from the model making fewer claims (Section~\ref{sec:matched}).
\item What the model gains in precision is mostly explained by dropping types of claim it tends to get wrong (Section~\ref{sec:matched}).
\item Bootstrap intervals over test games excluded zero for the improvement in reward, but a test over the five training seeds does not support it (Section~\ref{sec:outcome}).
\item On Charades-STA the analogous reward shows no benefit over IoU, and both RL rewards raise accuracy when every frame is blank (Section~\ref{sec:charades}).
\end{itemize}

\section{Setup}
\label{sec:setup}

\paragraph{Task.} The model sees a 10\,s clip of two-player Overcooked \citep{carroll2019utility} at 2 fps and writes up to 12 claims, each with a time, a player, a type and a short text. The game log gives the true events. A claim can match an event of a compatible type and player within 2\,s. Matching is one-to-one. Credit is full within 0.5\,s and falls linearly to zero at 2\,s. Precision is the credit over all claims, recall is the credit over the true events that we count, and F1 is their harmonic mean. Claims of types that the log cannot check count as misses.

\paragraph{Reward.} Let $A$ be an answer and $E$ the true events of its clip. The gain reward is
\begin{equation}
r(A) = F_1(A,E) - \tfrac{1}{3}\left[\overline{F_1}(A^{\mathrm{time}},E) + \overline{F_1}(A,E^{\mathrm{other}}) + F_1(A^{\mathrm{swap}},E)\right],
\label{eq:gain}
\end{equation}
where $\overline{F_1}$ is the mean over draws, $A^{\mathrm{time}}$ has its times redrawn at random in the clip (8 draws), $E^{\mathrm{other}}$ are the events of up to four clips of the same layout from other games, and $A^{\mathrm{swap}}$ exchanges the two players. The draws are seeded by the clip, so all answers to a clip face the same fakes. The control is $r(A)=F_1(A,E)$ with the same matcher. After the failure described above, a claim that does not name one player can only match events that have no single player. Both rewards use this rule.

\paragraph{Synthetic games.} Training games are played by scripted agents on the five layouts of \citet{carroll2019utility}, under the 2019 version of the game rules. Their pauses and movements are drawn from the human train split (Appendix~\ref{app:details}). The game log of each synthetic game gives its true events.

\paragraph{Training.} We use Qwen2.5-VL-3B \citep{bai2025qwen} with LoRA \citep{hu2021lora} of rank 16. Each seed starts with one epoch of supervised fine-tuning (SFT) on claims derived from the true events of 5{,}400 synthetic clips. From that checkpoint we run 100 steps of Group Relative Policy Optimization (GRPO) \citep{shao2024deepseekmath} with each reward, using 2 clips per step, 8 answers per clip and a learning rate of $2\times10^{-5}$. The two arms share the warm start, data, seed and number of steps. We report five seeds (0 to 4). A sixth seed was started but stopped during SFT, before any RL result was available.

\paragraph{Evaluation.} We train on synthetic games only. We test on 120 clips from 36 human games, 96 clips from 44 held-out synthetic games, and 90 clips from 15 pilot human games. The human games are the human--human games released by \citet{carroll2019utility}. The human test set comes from their test split, and the pilot set consists of 15 games from their train split, three per layout. No human game is used for training. Decoding is greedy. We report two kinds of uncertainty. The first is a 95\% bootstrap confidence interval over games of the per-clip difference averaged over seeds. The second is a two-sided paired $t$-test on the per-seed means. Only the second reflects how much training runs differ. The $p$-values are not corrected for multiple comparisons.

\section{What we observed}
\label{sec:outcome}

\begin{table}[t]
\centering\small
\caption{Overcooked, mean of five seeds. Gain is the reward of Eq.~\ref{eq:gain}. Swap is the F1 of the same answers with the two players exchanged.}
\label{tab:main}
\begin{tabular}{llcccccc}
\toprule
Test set & Model & F1 & Prec. & Rec. & Gain & Swap & Claims \\
\midrule
Human & SFT & 0.562 & 0.651 & 0.524 & 0.294 & 0.243 & 10.4 \\
 & + F1 reward & 0.567 & 0.668 & 0.518 & 0.295 & 0.251 & 10.1 \\
 & + gain reward & 0.561 & 0.690 & 0.494 & 0.315 & 0.213 & 9.1 \\
\midrule
Synthetic & SFT & 0.563 & 0.611 & 0.549 & 0.318 & 0.249 & 8.7 \\
 & + F1 reward & 0.583 & 0.637 & 0.567 & 0.336 & 0.250 & 8.6 \\
 & + gain reward & 0.580 & 0.680 & 0.525 & 0.353 & 0.221 & 7.5 \\
\midrule
Pilot & SFT & 0.566 & 0.639 & 0.544 & 0.315 & 0.230 & 9.9 \\
 & + F1 reward & 0.579 & 0.666 & 0.548 & 0.323 & 0.234 & 9.6 \\
 & + gain reward & 0.577 & 0.700 & 0.514 & 0.344 & 0.202 & 8.4 \\
\bottomrule
\end{tabular}
\end{table}

Table~\ref{tab:main} gives the means. On human games the two RL arms do not differ significantly on F1 ($p=0.48$), and the gain arm has the lower swapped-player score in all five seeds ($-0.038$, $p=0.011$). The same holds on the synthetic ($-0.030$, $p=0.023$) and pilot sets ($-0.032$, $p=0.027$). Taken alone, this suggests that the reward removed a shortcut at no cost.

Three things make that reading doubtful. First, the swapped-player score is one third of the penalty in Eq.~\ref{eq:gain}, so a lower value partly shows that the optimiser did its job. Second, the gain metric itself improves by only 0.020 on human games. The bootstrap over games gives $[+0.007,+0.032]$, but the per-seed differences are $+0.006$, $+0.007$, $+0.060$, $+0.002$ and $+0.023$ ($p=0.14$). The other two sets behave similarly (synthetic $p=0.22$, pilot $p=0.26$). Five seeds give little statistical power, so this does not show that the effect is zero. However, the interval over games ignores the variation between training runs. Third, the gain arm writes 1.0 fewer claims per clip on human games ($p=0.018$), 1.1 fewer on the synthetic set and 1.2 fewer on the pilot set. Its precision is higher and its recall lower.

\section{Is the model only saying less?}
\label{sec:matched}

A shorter answer has fewer chances to match under any fake. We therefore compare the arms at the same number of claims. For each clip and seed, let $k$ be the smaller of the two claim counts. We cut the longer answer to $k$ claims and rescore it. On human games this cuts the F1 arm in 330 of 600 pairs and the gain arm in 37, and the counts are already equal in the remaining 233. We choose the claims to keep in three ways.
\begin{itemize}
\setlength\itemsep{1pt}
\item \textbf{Random.} Keep $k$ claims at random, averaged over 20 draws. This is a weak baseline, since it drops good and bad claims alike.
\item \textbf{Claim type.} Keep the claims whose type this model most often gets right. A type here includes whether a single player is named. The rates come from a different test set (human and pilot use synthetic, synthetic uses human).
\item \textbf{Seed agreement.} Rank the claims by how many other seeds of the same arm also make them (same type and player, within 1\,s), and keep the top $k$. This is a strong baseline, because it draws on four other models.
\end{itemize}
Ties are broken at random. None of these uses the true events of the clip being cut. Rescoring the uncut answers reproduced every stored score exactly.

\begin{figure}[t]
\centering
\includegraphics[width=0.95\linewidth]{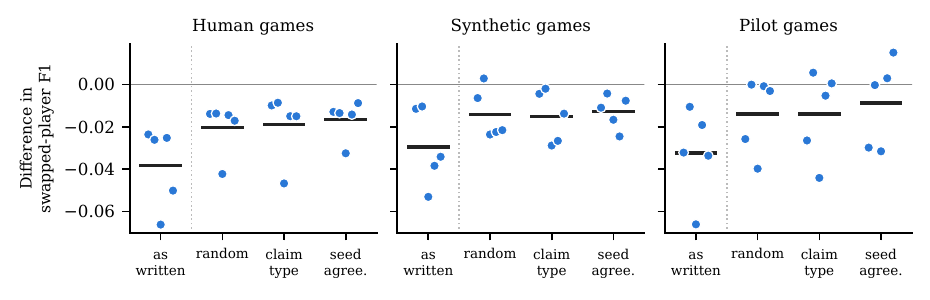}
\caption{Swapped-player F1, gain arm minus F1 arm. Each dot is one seed and the bar is the mean. Left of the dotted line the answers are as written. To its right, both arms are cut to the same number of claims in three ways. Values below zero favour the gain arm.}
\label{fig:seeds}
\end{figure}

\begin{table}[t]
\centering\small
\caption{Gain arm minus F1 arm, with $p$ from a paired $t$-test over five seeds in parentheses. Differences are computed before rounding, so they can differ from Table~\ref{tab:main} in the last digit.}
\label{tab:matched}
\begin{tabular}{llcccc}
\toprule
Metric & Test set & As written & Random & Claim type & Seed agreement \\
\midrule
Swap & Human & $-0.038$ (0.011) & $-0.020$ (0.021) & $-0.019$ (0.053) & $-0.016$ (0.016) \\
 & Synthetic & $-0.030$ (0.023) & $-0.014$ (0.054) & $-0.015$ (0.051) & $-0.013$ (0.023) \\
 & Pilot & $-0.032$ (0.027) & $-0.014$ (0.157) & $-0.014$ (0.207) & $-0.009$ (0.399) \\
\midrule
Gain & Human & $+0.020$ (0.143) & $+0.035$ (0.051) & $+0.023$ (0.111) & $+0.014$ (0.175) \\
 & Synthetic & $+0.017$ (0.219) & $+0.038$ (0.043) & $+0.016$ (0.137) & $+0.003$ (0.669) \\
 & Pilot & $+0.021$ (0.260) & $+0.044$ (0.056) & $+0.025$ (0.107) & $+0.011$ (0.346) \\
\midrule
F1 & Human & $-0.006$ (0.484) & $+0.027$ (0.083) & $+0.015$ (0.187) & $+0.005$ (0.510) \\
 & Synthetic & $-0.002$ (0.830) & $+0.035$ (0.040) & $+0.010$ (0.266) & $-0.002$ (0.726) \\
 & Pilot & $-0.002$ (0.881) & $+0.038$ (0.074) & $+0.018$ (0.129) & $+0.006$ (0.535) \\
\midrule
Precision & Human & $+0.022$ (0.151) & $+0.021$ (0.138) & $+0.003$ (0.750) & $-0.005$ (0.555) \\
 & Synthetic & $+0.043$ (0.064) & $+0.040$ (0.026) & $+0.005$ (0.546) & $-0.003$ (0.721) \\
 & Pilot & $+0.034$ (0.156) & $+0.035$ (0.095) & $+0.009$ (0.394) & $+0.001$ (0.936) \\
\bottomrule
\end{tabular}
\end{table}

Figure~\ref{fig:seeds} and Table~\ref{tab:matched} show the result. The drop in the swapped-player score shrinks by 47\% to 72\%, depending on the set and the rule. What is left is negative in every seed on human games under all three rules. On synthetic games it is borderline ($p$ between 0.023 and 0.054). On the pilot games it is not distinguishable from zero over seeds, although the bootstrap over games still excludes zero for the first two rules.

The gain arm is not simply dropping claims at random. Against random cuts it is better on F1 by 0.027 to 0.038. Cutting by claim type removes 44\% to 71\% of that advantage (from 0.027 to 0.015 on human games, 0.035 to 0.010 on synthetic games, and 0.038 to 0.018 on pilot games), and seed agreement removes most of the rest. The difference in precision is at most 0.009 under these two rules. Much of what the reward taught can be described as knowing which kinds of claim to leave out. That is a useful skill, but it is not what the reward was built for, and a simple filter reproduces a good part of it.

\section{A second task on Charades-STA}
\label{sec:charades}

Charades-STA \citep{gao2017tall}, built on Charades \citep{sigurdsson2016hollywood}, asks for the time span of a described action. There is one span per query, so the model cannot make fewer claims. The reward is the temporal intersection over union (IoU) minus the larger of two counterfactual scores. The first scores the same relative span against moments of other videos of the same scene, and the second scores the same span against other actions of the same video. The control is plain IoU. We take the larger of the two scores rather than their mean because, on hand-made answers, the mean still gave a positive reward to a fixed guess such as the first quarter of the video, while the larger score gave every answer that ignores the video a reward of at most zero. We train one SFT model and run each reward from it with three seeds, 100 steps each. Videos are sampled at 1 fps with at most 64 frames. We report recall at rank 1 at IoU thresholds of 0.5 and 0.7 (R1@0.5 and R1@0.7) and the mean IoU (mIoU) on the official test split (3{,}720 queries, 1{,}334 videos).

\begin{table}[t]
\centering\small
\caption{Charades-STA test. RL rows are means of three seeds from one SFT model. In the last column every frame is blank.}
\label{tab:charades}
\begin{tabular}{lccccc}
\toprule
Model & R1@0.5 & R1@0.7 & mIoU & Gain & R1@0.5, blank \\
\midrule
Zero-shot & 0.318 & 0.159 & 0.345 & 0.102 & 0.123 \\
SFT & 0.597 & 0.372 & 0.525 & 0.279 & 0.171 \\
+ IoU reward & 0.622 & 0.372 & 0.541 & 0.282 & 0.223 \\
+ gain reward & 0.601 & 0.357 & 0.527 & 0.284 & 0.200 \\
\bottomrule
\end{tabular}
\end{table}

The gain reward shows no benefit (Table~\ref{tab:charades}). Its R1@0.5 is 0.021 below that of the IoU arm. The bootstrap over videos gives $[-0.028,-0.013]$, but the seeds give $+0.004$, $-0.049$ and $-0.018$ ($p=0.31$), so three runs do not settle the sign. On the gain metric itself the two arms are level ($+0.002$, $p=0.86$).

With blank frames, R1@0.5 rises above that of the SFT model in all three seeds of both arms, by 0.052 for the IoU arm ($p=0.019$) and by 0.029 for the gain arm ($p=0.047$). The gain arm is lower than the IoU arm here in every seed ($-0.023$, $p=0.054$). It is tempting to read this as less reliance on the language prior, and we did so at first. However, its accuracy with the video is also lower. The mean per-query drop in IoU when the frames are removed is 0.314 for the gain arm and 0.309 for the IoU arm ($p=0.62$), so the gain arm does not depend more on the video.

\section{Possible explanations}

We did not test the following explanations directly.

\paragraph{The penalty has a cheap solution.} A claim that matches a fake about as often as it matches the truth adds little to Eq.~\ref{eq:gain}, so the reward gives little reason to make it. Leaving out such claims can lower the counterfactual scores without the model attending more to the video.

\paragraph{The SFT model had already moved away from the failure.} When training started from the base model, the ``both'' template appeared within 120 steps. In a single run from the SFT model with the old, permissive matcher, the share of ``both'' claims stayed at 3\% for 100 steps. So this particular shortcut was hardly present when the gain reward was applied.

\paragraph{Where the output has a fixed size, the cheap solution is absent.} On Charades-STA there is nothing to leave out, and the gain reward showed no benefit. The two tasks differ in many other ways, so this is only a hypothesis.

\section{Related work}

Several methods reward dependence on the visual input. T-GRPO in Video-R1 compares the same question with ordered and shuffled frames \citep{feng2025videor1}. CRPO trains on rollouts from the original and from flipped or reversed videos \citep{du2026crpo}. \citet{xu2026stop} subtracts a penalty when an answer is correct and unchanged after shuffling the frames, and studies how the strength of the penalty controls shortcuts. DVRP adds divergence terms between original, masked and perturbed images \citep{gao2026deltas}. These methods perturb the input. We keep the rollout and rescore the answer against fake references, so our results say nothing about whether those methods share the problem.

Other work measures how much of an RL gain is visual. \citet{sadhu2026verifiable} report gains without any visual input, and \citet{ye2026same} find that RL can improve benchmark scores without visual information during training. Biases in temporal grounding benchmarks were documented earlier \citep{otani2020uncovering,yuan2021closer}. Our blank-frame result is consistent with these findings.

Length is a known confound in preference optimisation. \citet{singhal2024long} report that a purely length-based reward reproduces most of the downstream improvement of RL from human feedback (RLHF) over supervised fine-tuning. In captioning, EVA-Cap reports that adding a precision reward shortens captions \citep{shi2026evacap}, and ClaimDiff-RL reports that holistic scalar rewards can reduce hallucination by increasing missing facts \citep{li2026claimdiff}. We find a related confound in a reward designed against shortcuts. Finally, the gap between our two kinds of uncertainty repeats a warning from deep RL about conclusions drawn from few runs \citep{henderson2018deep,agarwal2021deep}.

\section{Limitations}

We study one 3B model, one reward design and two tasks, with five and three seeds. The matched-count analysis was designed after we had seen the unmatched results, and we ran many tests, so $p$-values near 0.05 are weak evidence. Cutting an answer after the fact only approximates a model trained to say less. The clean control, an arm trained with a cost per claim, remains to be done. The claim-type rule uses hit rates from another test set and the agreement rule uses other seeds, so both give the cut side information that a single model does not have. All Charades-STA runs share one SFT model. We evaluated on the test sets many times during development. Some runs were stopped and resumed from checkpoints.

\section{Conclusion}

A reward that subtracts counterfactual scores lowered one of the scores it subtracted. Much of the apparent benefit is explained by saying less, or by choosing better what to leave out. Before reading a lower shortcut score as better grounding, we suggest three checks, namely comparing at equal output, comparing against a simple filter, and testing over training seeds.

\paragraph{Code and data.} We will release the code, the evaluation outputs and the scripts that produce every table and figure.

\bibliographystyle{tmlr}
\bibliography{refs}

\begin{thebibliography}{23}
\providecommand{\natexlab}[1]{#1}
\providecommand{\url}[1]{\texttt{#1}}
\expandafter\ifx\csname urlstyle\endcsname\relax
  \providecommand{\doi}[1]{doi: #1}\else
  \providecommand{\doi}{doi: \begingroup \urlstyle{rm}\Url}\fi

\bibitem[Agarwal et~al.(2021)Agarwal, Schwarzer, Castro, Courville, and
  Bellemare]{agarwal2021deep}
Rishabh Agarwal, Max Schwarzer, Pablo~Samuel Castro, Aaron Courville, and
  Marc~G. Bellemare.
\newblock Deep reinforcement learning at the edge of the statistical precipice.
\newblock In \emph{Advances in Neural Information Processing Systems
  (NeurIPS)}, 2021.

\bibitem[Bai et~al.(2025)Bai, Chen, Liu, Wang, Ge, Song, Dang, Wang, Wang,
  Tang, Zhong, Zhu, Yang, Li, Wan, Wang, Ding, Fu, Xu, Ye, Zhang, Xie, Cheng,
  Zhang, Yang, Xu, and Lin]{bai2025qwen}
Shuai Bai, Keqin Chen, Xuejing Liu, Jialin Wang, Wenbin Ge, Sibo Song, Kai
  Dang, Peng Wang, Shijie Wang, Jun Tang, Humen Zhong, Yuanzhi Zhu, Mingkun
  Yang, Zhaohai Li, Jianqiang Wan, Pengfei Wang, Wei Ding, Zheren Fu, Yiheng
  Xu, Jiabo Ye, Xi~Zhang, Tianbao Xie, Zesen Cheng, Hang Zhang, Zhibo Yang,
  Haiyang Xu, and Junyang Lin.
\newblock {Qwen2.5-VL} technical report.
\newblock \emph{arXiv preprint arXiv:2502.13923}, 2025.

\bibitem[Carroll et~al.(2019)Carroll, Shah, Ho, Griffiths, Seshia, Abbeel, and
  Dragan]{carroll2019utility}
Micah Carroll, Rohin Shah, Mark~K. Ho, Thomas~L. Griffiths, Sanjit~A. Seshia,
  Pieter Abbeel, and Anca Dragan.
\newblock On the utility of learning about humans for human-{AI} coordination.
\newblock In \emph{Advances in Neural Information Processing Systems
  (NeurIPS)}, 2019.

\bibitem[Du et~al.(2026)Du, Liu, Qin, Han, Gu, Zhu, Zhang, Liu, Chen, and
  Guo]{du2026crpo}
Dazhao Du, Jian Liu, Jialong Qin, Tao Han, Bohai Gu, Fangqi Zhu, Yujia Zhang,
  Eric Liu, Xi~Chen, and Song Guo.
\newblock Learning spatiotemporal sensitivity in video {LLMs} via
  counterfactual reinforcement learning.
\newblock \emph{arXiv preprint arXiv:2605.21988}, 2026.

\bibitem[Feng et~al.(2025)Feng, Gong, Li, Guo, Wang, Peng, Wu, Zhang, Wang, and
  Yue]{feng2025videor1}
Kaituo Feng, Kaixiong Gong, Bohao Li, Zonghao Guo, Yibing Wang, Tianshuo Peng,
  Junfei Wu, Xiaoying Zhang, Benyou Wang, and Xiangyu Yue.
\newblock {Video-R1}: Reinforcing video reasoning in {MLLMs}.
\newblock In \emph{Advances in Neural Information Processing Systems
  (NeurIPS)}, 2025.

\bibitem[Gao et~al.(2017)Gao, Sun, Yang, and Nevatia]{gao2017tall}
Jiyang Gao, Chen Sun, Zhenheng Yang, and Ram Nevatia.
\newblock {TALL}: Temporal activity localization via language query.
\newblock In \emph{IEEE International Conference on Computer Vision (ICCV)},
  2017.

\bibitem[Gao et~al.(2023)Gao, Schulman, and Hilton]{gao2022scaling}
Leo Gao, John Schulman, and Jacob Hilton.
\newblock Scaling laws for reward model overoptimization.
\newblock In \emph{International Conference on Machine Learning (ICML)}, 2023.

\bibitem[Gao et~al.(2026)Gao, Wang, Yan, Wu, and Jiang]{gao2026deltas}
Shujian Gao, Yuan Wang, Jiangtao Yan, Zuxuan Wu, and Yu-Gang Jiang.
\newblock Thinking with deltas: Incentivizing reinforcement learning via
  differential visual reasoning policy.
\newblock \emph{arXiv preprint arXiv:2601.06801}, 2026.

\bibitem[Geirhos et~al.(2020)Geirhos, Jacobsen, Michaelis, Zemel, Brendel,
  Bethge, and Wichmann]{geirhos2020shortcut}
Robert Geirhos, J{\"o}rn-Henrik Jacobsen, Claudio Michaelis, Richard Zemel,
  Wieland Brendel, Matthias Bethge, and Felix~A. Wichmann.
\newblock Shortcut learning in deep neural networks.
\newblock \emph{Nature Machine Intelligence}, 2:\penalty0 665--673, 2020.

\bibitem[Goyal et~al.(2017)Goyal, Khot, Summers-Stay, Batra, and
  Parikh]{goyal2016making}
Yash Goyal, Tejas Khot, Douglas Summers-Stay, Dhruv Batra, and Devi Parikh.
\newblock Making the {V} in {VQA} matter: Elevating the role of image
  understanding in visual question answering.
\newblock In \emph{IEEE Conference on Computer Vision and Pattern Recognition
  (CVPR)}, 2017.

\bibitem[Henderson et~al.(2018)Henderson, Islam, Bachman, Pineau, Precup, and
  Meger]{henderson2018deep}
Peter Henderson, Riashat Islam, Philip Bachman, Joelle Pineau, Doina Precup,
  and David Meger.
\newblock Deep reinforcement learning that matters.
\newblock In \emph{AAAI Conference on Artificial Intelligence}, 2018.

\bibitem[Hu et~al.(2022)Hu, Shen, Wallis, Allen-Zhu, Li, Wang, Wang, and
  Chen]{hu2021lora}
Edward~J. Hu, Yelong Shen, Phillip Wallis, Zeyuan Allen-Zhu, Yuanzhi Li, Shean
  Wang, Lu~Wang, and Weizhu Chen.
\newblock {LoRA}: Low-rank adaptation of large language models.
\newblock In \emph{International Conference on Learning Representations
  (ICLR)}, 2022.

\bibitem[Li et~al.(2026)Li, Shen, Ma, Guo, Chen, Chen, Wang, Tang, Zhou, and
  Cheng]{li2026claimdiff}
Tianle Li, Xuyang Shen, Yan Ma, Rongxin Guo, Shaoxiang Chen, Jiacheng Chen,
  Haochen Wang, Hongyang Tang, Yucong Zhou, and Yu~Cheng.
\newblock {ClaimDiff-RL}: Fine-grained caption reinforcement learning through
  visual claim comparison.
\newblock \emph{arXiv preprint arXiv:2605.20278}, 2026.

\bibitem[Otani et~al.(2020)Otani, Nakashima, Rahtu, and
  Heikkil{\"a}]{otani2020uncovering}
Mayu Otani, Yuta Nakashima, Esa Rahtu, and Janne Heikkil{\"a}.
\newblock Uncovering hidden challenges in query-based video moment retrieval.
\newblock In \emph{British Machine Vision Conference (BMVC)}, 2020.

\bibitem[Sadhu \& Cooper(2026)Sadhu and Cooper]{sadhu2026verifiable}
Avyay Sadhu and Patrick Cooper.
\newblock What do verifiable rewards teach video-language models about time?
  {A} controlled multi-model study.
\newblock \emph{arXiv preprint arXiv:2610.03792}, 2026.
\newblock Accepted to WACV 2027.

\bibitem[Shao et~al.(2024)Shao, Wang, Zhu, Xu, Song, Bi, Zhang, Zhang, Li, Wu,
  and Guo]{shao2024deepseekmath}
Zhihong Shao, Peiyi Wang, Qihao Zhu, Runxin Xu, Junxiao Song, Xiao Bi, Haowei
  Zhang, Mingchuan Zhang, Y.~K. Li, Y.~Wu, and Daya Guo.
\newblock {DeepSeekMath}: Pushing the limits of mathematical reasoning in open
  language models.
\newblock \emph{arXiv preprint arXiv:2402.03300}, 2024.

\bibitem[Shi et~al.(2026)Shi, Hou, Leng, Wang, Zhang, Lu, Ye, and
  Wu]{shi2026evacap}
Jiapeng Shi, Qiuxia Hou, Jiaqi Leng, Junke Wang, Yanhao Zhang, Haonan Lu, Ziyi
  Ye, and Zuxuan Wu.
\newblock {EVA-Cap}: Optimizing audiovisual video captioning via event-centric
  alignment.
\newblock \emph{arXiv preprint arXiv:2610.22186}, 2026.
\newblock Accepted at NeurIPS 2026.

\bibitem[Sigurdsson et~al.(2016)Sigurdsson, Varol, Wang, Farhadi, Laptev, and
  Gupta]{sigurdsson2016hollywood}
Gunnar~A. Sigurdsson, G{\"u}l Varol, Xiaolong Wang, Ali Farhadi, Ivan Laptev,
  and Abhinav Gupta.
\newblock {Hollywood} in homes: Crowdsourcing data collection for activity
  understanding.
\newblock In \emph{European Conference on Computer Vision (ECCV)}, 2016.

\bibitem[Singhal et~al.(2024)Singhal, Goyal, Xu, and Durrett]{singhal2024long}
Prasann Singhal, Tanya Goyal, Jiacheng Xu, and Greg Durrett.
\newblock A long way to go: Investigating length correlations in {RLHF}.
\newblock In \emph{Conference on Language Modeling (COLM)}, 2024.

\bibitem[Wang et~al.(2025)Wang, Wang, Xu, Du, Lin, Xiao, Yue, Ju, Zhang, Yang,
  Fang, He, Luo, Wang, Lin, Luan, and Jin]{wang2025timer1}
Ye~Wang, Ziheng Wang, Boshen Xu, Yang Du, Kejun Lin, Zihan Xiao, Zihao Yue,
  Jianzhong Ju, Liang Zhang, Dingyi Yang, Xiangnan Fang, Zewen He, Zhenbo Luo,
  Wenxuan Wang, Junqi Lin, Jian Luan, and Qin Jin.
\newblock {Time-R1}: Post-training large vision language model for temporal
  video grounding.
\newblock \emph{arXiv preprint arXiv:2503.13377}, 2025.

\bibitem[Xu(2026)]{xu2026stop}
Zekun Xu.
\newblock When does a video-language model stop watching? {Reward} strength
  controls the formation and reversal of visual shortcuts in multimodal {RLVR}.
\newblock \emph{arXiv preprint arXiv:2606.22043}, 2026.

\bibitem[Ye et~al.(2026)Ye, Jiang, Chen, Wang, Zhang, Chen, Wu, Zheng, and
  Chen]{ye2026same}
Haocun Ye, Xinlong Jiang, Qile Chen, Bingyu Wang, Teng Zhang, Shubai Chen,
  Tingyu Wu, Zhenkun Zheng, and Yiqiang Chen.
\newblock Same reward, different skills: When multimodal {RL} learns to look.
\newblock \emph{arXiv preprint arXiv:2610.01908}, 2026.

\bibitem[Yuan et~al.(2021)Yuan, Lan, Wang, Chen, Wang, and Zhu]{yuan2021closer}
Yitian Yuan, Xiaohan Lan, Xin Wang, Long Chen, Zhi Wang, and Wenwu Zhu.
\newblock A closer look at temporal sentence grounding in videos: Dataset and
  metric.
\newblock \emph{arXiv preprint arXiv:2101.09028}, 2021.

\end{thebibliography}

\appendix
\section{Further details}
\label{app:details}

\paragraph{Reward hacking run.} Table~\ref{tab:hack} gives the run from the introduction. It is a single run per reward, trained from the base model with the old matcher. Its validation set drew 4 of the 96 clips twice. At step 120 the fakes of the F1 run were 0.30 (time), 0.34 (other clip) and 0.35 (swap), so the gain stayed near 0.02. Rescored with the corrected matcher, on a corrected validation set, its F1 is 0.000. The gain run did not exploit the matcher, but its F1 at step 120 was barely above its starting value.

\paragraph{Training settings.} All training uses AdamW without weight decay. SFT uses a learning rate of $10^{-4}$ with 20 warm-up steps and cosine decay to 10\% of that rate, 8 clips per step and 675 steps. GRPO uses temperature 1.0, a KL weight of 0.02 and at most 400 new tokens (48 on Charades-STA). LoRA has rank 16 and $\alpha=32$. For Charades-STA we hold out 1{,}232 of the 12{,}408 training queries for validation, and SFT is one epoch over the remaining 11{,}176 (1{,}397 steps of 8 queries). Each run fits on one 24\,GB GPU.

\paragraph{Synthetic games.} The scripted agents choose between goals with a Boltzmann rule and make occasional slips and counter drops. An agent that cannot reach a pot brings ingredients and dishes to the shared counters. Pause and move lengths are drawn from the run lengths of the human train split, which contains the pilot games, and the final scores of that split served as a reference when we tuned the agents. No other information from human games is used. In 50 held-out synthetic games, the deliveries in the event log matched the final score in all 50, and no impossible state occurred. Event rates per minute are broadly similar to those of human games, except on the counter\_circuit layout, where the scripted agents deliver about half as many soups as humans.

\paragraph{Equal counts without cutting.} In 233 of 600 human pairs both arms wrote the same number of claims. There the gain arm differs by $-0.016$ in swapped-player F1, $+0.007$ in gain and $-0.002$ in F1. On the pilot set (142 of 450) the values are $-0.006$, $+0.014$ and $+0.005$, and on synthetic clips (167 of 480) $-0.004$, $-0.020$ and $-0.021$. These pairs are selected by the models' own behaviour, so we read them only as a rough check.

\begin{table}[H]
\centering\small
\caption{Training from the base model, without SFT. Validation clips, one run each.}
\label{tab:hack}
\begin{tabular}{lcccc}
\toprule
 & \multicolumn{2}{c}{F1 reward} & \multicolumn{2}{c}{Gain reward} \\
Step & F1 & Gain & F1 & Gain \\
\midrule
0 & 0.134 & 0.002 & 0.134 & 0.002 \\
30 & 0.276 & 0.024 & 0.126 & 0.002 \\
60 & 0.293 & 0.023 & 0.205 & 0.011 \\
90 & 0.307 & 0.022 & 0.246 & 0.015 \\
120 & 0.348 & 0.020 & 0.146 & 0.006 \\
\bottomrule
\end{tabular}
\end{table}

\end{document}